\documentclass[runningheads]{llncs}
\usepackage[T1]{fontenc}

\usepackage{subcaption}
\usepackage{chemformula}
\usepackage[version=4]{mhchem}
\usepackage{graphicx}
\usepackage{multirow}
\usepackage{float}
\usepackage{enumitem}

\begin{document}

\title{A Hybrid Lightweight DNN Framework for Artificial Degreening Detection in Lemons Leveraging Hyperspectral Imaging}

\author{
Neha Naik$^{\dagger}$\orcidID{0009-0002-7504-9602} \and
Narayan Vetrekar$^{\dagger,*}$\orcidID{0000-0002-6921-6163} \and
R. S. Gad$^{\dagger}$\orcidID{0000-0003-4575-0510} \and
Raghavendra Ramachandra$^{\ddagger}$\orcidID{0000-0003-0484-3956}
}

\authorrunning{N. Naik et al.}

\institute{
$^{\dagger}$School of Physical and Applied Sciences, Goa University, Goa, India\\
$^{\ddagger}$SAFE Centre, Norwegian University of Science and Technology, Gjøvik, Norway\\
\email{\{nehanaik,vetrekarnarayan\}@unigoa.ac.in}\\
$^{*}$Corresponding author: Narayan Vetrekar
}

\maketitle              
\begin{abstract} 
Artificial degreening is used in the fruit supply chain to modify peel colour, raising concerns about the reliability of visual inspection for distinguishing naturally and artificially degreened fruits. In lemons, surface appearance alone may not reveal subtle differences associated with degreening treatments, highlighting the need for reliable, non-destructive approaches. This study presents a hyperspectral imaging-based framework for distinguishing naturally and artificially degreened lemons. A customized hyperspectral imaging system was developed to acquire surface reflectance images across 23 narrow spectral bands spanning 500–720 nm. Using this system, the Hyperspectral Lemon Degreening (HLD) database was established, comprising 206,080 images from 112 lemons under natural and artificial degreening conditions. The proposed framework combines Binarized Statistical Image Features (BSIF) and Log-Gabor (LG) descriptors across all 23 spectral bands to integrate complementary textural and frequency-oriented information. The fused features are refined using Minimum Redundancy Maximum Relevance (mRMR) feature selection and classified using a deep neural network (DNN). All the experimental evaluation protocol has been clarified to include an 80:20 train–test split, with 10-fold cross-validation performed by random selection of lemons including their samples in the train-test split. The proposed method achieved an highest average classification accuracy of 97.02\%. Comparisons with conventional handcrafted and deep-learning-based feature representations assess its classification performance, demonstrating the potential of the proposed framework for non-destructive differentiation between naturally and artificially degreened lemons.

\end{abstract}

\section{Introduction}
\vspace{-4mm}

Lemons are widely consumed citrus fruits valued for their vitamin C, flavonoid, and antioxidant content \cite{Wang2024}. As non-climacteric fruits, they generally do not exhibit a postharvest climacteric rise in respiration or ethylene production \cite{doi:10.1080/19440049.2018.1449969}. Peel colour varies with cultivar, maturity, and growing conditions. Mature lemons may retain a green peel in tropical and subtropical regions, whereas cooler conditions can promote chlorophyll degradation and yellowing \cite{Rymbai-2024,Serna-2022}. Since consumers often associate yellow peel with maturity and desirable quality, colour is an important external attribute influencing market acceptance and is addressed by applicable European Union marketing regulations \cite{morales2020impact}. Consequently, mature green lemons may undergo postharvest degreening to improve their appearance without necessarily causing substantial changes in internal fruit quality under appropriate treatment conditions \cite{Morales2022}.

Commercial degreening typically uses ethylene under controlled conditions \cite{doi:10.1080/19440049.2018.1449969,BRECHT2019481}. However, cheaper alternatives, such as industrial-grade calcium carbide (\ch{CaC2}), may be used due to cost and availability \cite{ahmed2025}. Its reaction with moisture releases acetylene (\ch{C2H2}), inducing peel-colour changes, while hazardous impurities such as arsenic and phosphine raise food-safety concerns \cite{Orok2024}. This highlights the need for non-destructive methods to distinguish naturally and artificially degreened lemons, a comparatively underexplored problem \cite{kanwal2025}.

\vspace{-2mm}
\subsection{Related Work and Contributions}
\vspace{-2mm}

Distinguishing naturally and artificially degreened lemons is challenging because external appearance may not reveal subtle treatment-related differences. Conventional quality assessment relies on visual and tactile attributes, including peel colour, shape, size, firmness, and surface defects \cite{Vetrekar2023}. However, manual inspection is subjective and operator-dependent, limiting the detection of subtle differences \cite{sun2026}.

Analytical methods, including chemical titration, chromatography, spectrophotometry, and physicochemical measurements, are also used for fruit quality assessment \cite{faqeerzada2025}. Their requirements for sample preparation, specialized equipment, and analysis time may limit rapid, large-scale inspection \cite{velasquez2024}.

Hyperspectral imaging (HSI) combines spatial information with reflectance measurements across narrow wavelength bands, enabling the analysis of surface characteristics beyond those captured by conventional RGB imaging \cite{lee2025}. Its applications include fruit maturity assessment, disease and bruise detection, defect identification, variety discrimination, and quality evaluation \cite{prabhu}. Deep learning enables discriminative feature extraction from image data \cite{ahmed2025}, while handcrafted descriptors combined with feature selection and classification provide an alternative approach \cite{vetrekar2022collaborative}.

Despite these developments, HSI-based discrimination of naturally and artificially degreened lemons remains underexplored. Prabhu et al. \cite{Anish} used multispectral imaging with eight bands  (500-1000nm) across vis-nir regions, whereas this study employs 23 bands (500--720 nm) and introduces the HLD database, comprising 206,080 image observations from 112 lemons. The proposed framework fuses BSIF and Log-Gabor (LG) features across all bands, selects 300 features using mRMR, and performs classification using a deep neural network (DNN). Its performance is compared with handcrafted descriptors, deep-learning features, and spectral band-fusion approaches. Evaluation was performed using an 80:20 lemon-level training--testing split, with 44 lemons per class for training and 12 per class for testing. With 10-fold cross-validation performed on the dataset at lemon level including there samples. Normalization and mRMR feature selection were fitted using only the training data and applied to the corresponding test data.
The main contributions of this work are summarized as follows:
\vspace{-2mm}

\begin{itemize}[label=\textbullet]
    \item We develop a customized hyperspectral imaging system to acquire lemon surface reflectance images across 23 spectral bands spanning 500--720 nm to investigate differences between naturally and artificially degreened lemons.

    \item We present the Hyperspectral Lemon Degreening (HLD) database, comprising 206,080 image observations from 112 lemons under natural and artificial degreening conditions, providing a dataset for research on hyperspectral-based lemon degreening discrimination.

    \item We present an application-level framework that integrates established techniques by combining BSIF and Log-Gabor (LG) features across all 23 spectral bands, selecting 300 discriminative features using mRMR fitted on training data, and employing a DNN classifier to distinguish naturally and artificially degreened lemons.

    \item we present the experimental evaluation protocol which has been clarified to include an 80:20 train–test split, with 10-fold cross-validation performed by randomly selecting lemons along with their corresponding samples for the train–test split. The proposed method is compared with handcrafted feature descriptors, deep-learning-based feature representations, and spectral-band fusion approaches to assess the classification performance of the integrated feature representation.
\end{itemize}

The remainder of this paper is organized as follows. Section~\ref{sec:experimental_setup} describes the experimental setup and the HLD database. Section~\ref{sec:methodology} presents the proposed methodology. Section~\ref{sec:results} reports the experimental results and ablation studies. Finally, Section~\ref{sec:conclusion} concludes the paper.

\vspace{-2mm}

\section{Hyperspectral Imaging System and Database}
\vspace{-3mm}
\label{sec:experimental_setup}
A custom hyperspectral imaging system was developed to acquire reflectance images across 23 spectral bands spanning 500--720~nm. It comprised a 1.3-megapixel BCi5-U-M-40-LP monochrome CMOS camera (C-Cam Technologies; $1280 \times 1080$ pixels), a 50.2-mm Xenoplan C-mount lens (Schneider Optics; $f/2.8$), and a VariSpec VIS liquid crystal tunable filter (LCTF) with a 20-mm clear aperture and a 400--720~nm operating range. The optical assembly also included a CSI-1542 VIS relay lens (0.997$\times$ magnification) and Schneider objective lenses of 35~mm ($f/1.9$) and 16~mm ($f/1.4$).
\vspace{-4mm}

\begin{figure}
    \centering
    \includegraphics[width=1\linewidth]{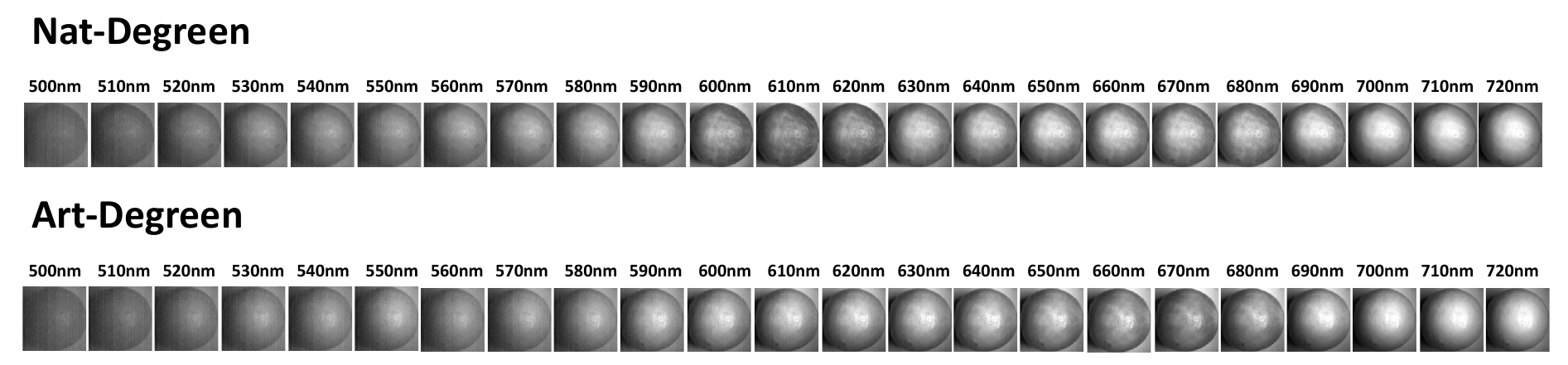}
    \caption{Naturally and artificially degreened Lemon sample images collected across 23 bands ranging between 500nm and 720nm range}
    \label{fig:sample}
    \vspace{-6mm}
\end{figure}
\vspace{-2mm}
\subsection{Hyperspectral Lemon Database (HLD)}

A total of 112 freshly harvested lemons of a single variety were collected, comprising 56 naturally degreened and 56 artificially degreened samples. Artificial degreening was performed under a single experimental condition in a closed chamber using 40 g of calcium carbide (\ch{CaC2}) and 10 L of water for 2--3 days. Calcium carbide releases acetylene gas (\ch{C2H2}) upon reaction with water, thereby accelerating chlorophyll degradation and peel colour change. The chemical reaction is represented as
\begin{equation}
\ce{CaC2 + 2H2O -> C2H2 + Ca(OH)2}
\label{eq:chemical_reaction}
\end{equation}
Both categories were maintained under identical environmental conditions throughout the acquisition process to ensure consistency.

Using the developed hyperspectral imaging system, a dedicated Hyperspectral Lemon Database (HLD) was created for artificial degreening detection. The database comprises two classes: naturally degreened (Nat-Degreen) and artificially degreened (Art-Degreen) lemons, as illustrated in Fig.~\ref{fig:sample}. Hyperspectral images were acquired across 23 spectral bands spanning 500--720~nm. Each lemon was imaged during two acquisition sessions from both front and back surfaces. Ten non-overlapping regions of interest (ROIs) were manually extracted from each surface. This acquisition protocol yielded 103,040 naturally degreened and 103,040 artificially degreened image observations, resulting in a total of 206,080 hyperspectral image observations. Multiple observations originated from the same lemon and may therefore be correlated; accordingly, the total image count does not represent the number of independent biological samples. To prevent data leakage between training and testing, all observations from a given lemon were kept within the same partition during each train--test split. A summary of the database is presented in Table~\ref{tab:HLD_details}.
\vspace{-10mm}
\begin{table}[H]
\centering
\caption{Statistical details of sample images acquired under the HLD database}
\renewcommand{\arraystretch}{1.2}

\resizebox{\linewidth}{!}{%
\begin{tabular}{|c|c|c|c|c|c|c|c|}
\hline
\textbf{HLD Database} & \textbf{Lemon} & \textbf{Session} & \textbf{Samples} & \textbf{Bands} & \textbf{Sides} & \textbf{Regions} & \textbf{Total Samples} \\
\hline
Nat-Degreen & 56 & 2 & 2 & 23 & 2 & 10 & 103040 \\
\hline
Art-Degreen & 56 & 2 & 2 & 23 & 2 & 10 & 103040 \\
\hline
\multicolumn{7}{|c|}{\textbf{Total Samples}} & \textbf{206080} \\
\hline
\end{tabular}
}

\label{tab:HLD_details}
\vspace{-6mm}
\end{table}

\section{Methodology}
\vspace{-3mm}
\label{sec:methodology}

This section presents the proposed methodology for distinguishing naturally and artificially degreened lemons using hyperspectral imaging. It describes the proposed feature-fusion and classification framework, followed by the handcrafted feature descriptors, deep learning-based feature extraction methods, and feature fusion approaches used for comparative evaluation.
\vspace{-4mm}
\subsection{Proposed Hybrid DNN Framework}
\vspace{-2mm}
\label{ssec:proposed}

The proposed framework integrates complementary textural and image-structure descriptors, the Minimum Redundancy Maximum Relevance (mRMR) feature selection technique, and a deep neural network (DNN) classifier. Binarized Statistical Image Features (BSIF) characterize local texture patterns by convolving image patches with statistically learned filters and encoding their responses into binary descriptors. In contrast, Log-Gabor (LG) descriptors capture frequency- and orientation-dependent image characteristics. Combining these descriptors provides a complementary feature representation for hyperspectral lemon degreening classification \cite{Vetrekar2023}.

\begin{figure}
    \centering
    \includegraphics[width=1\linewidth]{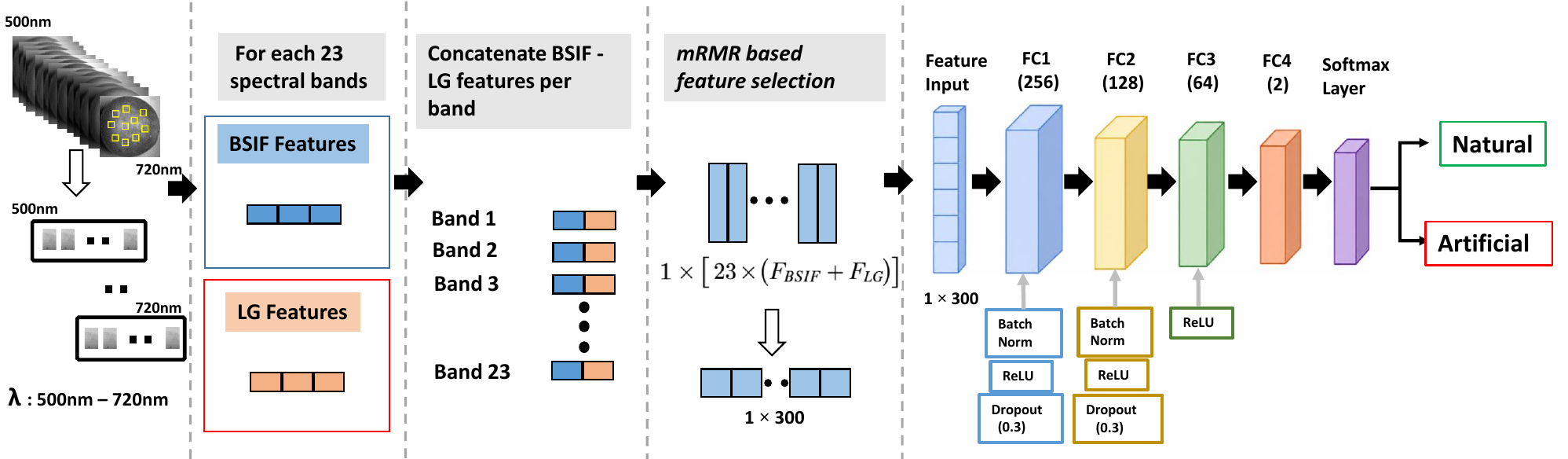}
\caption{Architecture of the proposed deep neural network (DNN) classifier used for feature-based lemon degreening classification.}
    \label{fig:proposed}
\vspace{-4mm}
\end{figure}

To reduce feature dimensionality and redundancy, the Minimum Redundancy Maximum Relevance (mRMR) algorithm is employed to select informative features from the fused representation. The selected features are subsequently classified using a DNN, which learns nonlinear decision boundaries from the extracted feature vectors. The architecture of the proposed DNN classifier is illustrated in Figure~\ref{fig:proposed}.

Each lemon sample is represented by a hyperspectral cube,
\(\mathbf{X}(x,y,\lambda)\),

\begin{equation}
\mathbf{X}(x,y,\lambda)
=
\{I_1(x,y),I_2(x,y),\ldots,I_{23}(x,y)\},
\label{eq:spec_cube}
\end{equation}

where \(I_{\lambda}(x,y)\) denotes the image acquired at the
\(\lambda^{\mathrm{th}}\) spectral band, with
\(\lambda=1,2,\ldots,23\).

To preserve localized spatial information, ten non-overlapping regions of interest (ROIs), each of size \(151\times151\) pixels, were manually extracted from each spectral-band image,

\begin{equation}
\mathcal{P}_{\lambda}
=
\{P_{\lambda1},P_{\lambda2},\ldots,P_{\lambda10}\},
\label{eq:patch_extract}
\end{equation}

where \(\mathcal{P}_{\lambda}\) denotes the set of ROIs extracted from the
\(\lambda^{\mathrm{th}}\) spectral band, and \(P_{\lambda i}\) represents the
\(i^{\mathrm{th}}\) ROI. Corresponding ROIs across the spectral bands are used to construct the fused feature representation. Although multiple observations are obtained from each lemon, all observations associated with a given lemon are assigned exclusively to either the training or test partition within an individual split to prevent overlap between these partitions.

For each ROI \(P_{\lambda i}\), Binarized Statistical Image Features (BSIF) and Log-Gabor (LG) descriptors are independently extracted to characterize complementary textural and image-structure information. The resulting feature vectors are fused across the 23 spectral bands before feature selection and classification, as illustrated in Fig.~\ref{fig:proposed}.

For each ROI \(P_{\lambda i}\), the image is first normalized and contrast-enhanced using adaptive histogram equalization. The BSIF descriptor is subsequently computed by convolving the enhanced ROI with a set of statistically learned Independent Component Analysis (ICA) filters. The response of the \(k^{\mathrm{th}}\) filter is expressed as

\begin{equation}
R_k^{(\lambda,i)}(u,v)
=
\sum_{m=-a}^{a}\sum_{n=-b}^{b}
W_k(m,n)\,
P_{\lambda i}(u+m,v+n),
\label{eq:bsif_response}
\end{equation}

where \(W_k\) denotes the \(k^{\mathrm{th}}\) learned ICA filter, \((u,v)\) represents the pixel location, and \(a\) and \(b\) define the filter dimensions.

The BSIF code is obtained by thresholding each filter response,

\begin{equation}
B^{(\lambda,i)}(u,v)
=
\sum_{k=1}^{K}
2^{k-1}
\delta
\!\left(
R_k^{(\lambda,i)}(u,v)
\right),
\label{eq:bsif_code}
\end{equation}

where

\[
\delta(R)=
\begin{cases}
1, & R>0,\\
0, & R\le0.
\end{cases}
\]

The normalized histogram of the encoded BSIF codes is computed to obtain the BSIF feature vector,

\begin{equation}
\mathbf{f}_{\mathrm{BSIF}}^{(\lambda,i)}
=
\mathrm{Hist}
\!\left(
B^{(\lambda,i)}
\right),
\label{eq:bsif}
\end{equation}

where \(\mathrm{Hist}(\cdot)\) denotes the normalized histogram of the BSIF codes.

The LG feature vector extracted from the \(i^{\mathrm{th}}\) ROI of the
\(\lambda^{\mathrm{th}}\) spectral band is represented as

\begin{equation}
\mathbf{f}_{\mathrm{LG}}^{(\lambda,i)}
=
\Phi_{\mathrm{LG}}(P_{\lambda i}),
\label{eq:lg}
\end{equation}

where \(\Phi_{\mathrm{LG}}(\cdot)\) denotes the Log-Gabor operator that computes multi-scale orientation-based texture descriptors.

The BSIF and Log-Gabor feature vectors are concatenated to construct a complementary feature representation,

\begin{equation}
\mathbf{F}^{(\lambda,i)}
=
\mathbf{f}_{\mathrm{BSIF}}^{(\lambda,i)}
\oplus
\mathbf{f}_{\mathrm{LG}}^{(\lambda,i)},
\label{eq:fusion}
\end{equation}

where \(\oplus\) denotes feature vector concatenation. This fusion combines the information captured by the two descriptors. The resulting feature representations are integrated across all 23 spectral bands to form the input representation for the proposed classification framework.

The fused feature vector is normalized using z-score normalization,

\begin{equation}
\hat{\mathbf{F}}^{(\lambda,i)}
=
\frac{\mathbf{F}^{(\lambda,i)}-\boldsymbol{\mu}}
{\boldsymbol{\sigma}},
\label{eq:zscore}
\end{equation}

where \(\boldsymbol{\mu}\) and \(\boldsymbol{\sigma}\) denote the mean and standard deviation computed from the training data. The same normalization parameters are applied to the corresponding test data.

The normalized feature vector is processed using the Minimum Redundancy Maximum Relevance (mRMR) algorithm to select informative features while reducing redundancy.
\begin{equation}
\tilde{\mathbf{F}}^{(\lambda,i)}
=
\mathrm{mRMR}
\left(
\hat{\mathbf{F}}^{(\lambda,i)}
\right),
\label{eq:mrmr}
\end{equation}

where \(\tilde{\mathbf{F}}^{(\lambda,i)}\) denotes the selected 300-dimensional feature vector. The mRMR feature-selection procedure is fitted using the training data within each split, and the resulting feature indices are applied to the corresponding test data. The selected features are supplied to the DNN, which consists of a feature input layer followed by three fully connected hidden layers containing 256, 128, and 64 neurons, respectively. Each hidden layer employs the Rectified Linear Unit (ReLU) activation function,

\begin{equation}
\mathrm{ReLU}(q)=\max(0,q),
\end{equation}

where \(q\) denotes the input to the activation function. Dropout layers with probabilities of 0.5 and 0.3 are incorporated after the first and second hidden layers, respectively, to regularize training.

The output layer consists of two neurons corresponding to the naturally and artificially degreened classes. The predicted class probabilities are computed using the Softmax function,
\vspace{-2mm}
\begin{equation}
P(i)=
\frac{e^{z_i}}
{\sum_{j=1}^{2}e^{z_j}},
\end{equation}

where \(P(i)\) denotes the probability of the \(i^{\mathrm{th}}\) class, \(z_i\) is the logit produced by the corresponding output neuron, and \(j\) is the summation index over all output classes.

The DNN is trained using Adam with an initial learning rate of \(10^{-3}\), a mini-batch size of 16, and 100 epochs, with training samples shuffled before each epoch. The network comprises four fully connected layers (\(300\rightarrow256\rightarrow128\rightarrow64\rightarrow2\)), with batch normalization, ReLU activation, and dropout in the hidden layers. It contains 119,106 trainable parameters, requiring approximately 0.454 MiB of storage at 32-bit precision. The dense layers require an estimated 117,888 MACs (0.236 million FLOPs) per input sample, excluding other operations and feature extraction.

Evaluation was performed using an 80:20 lemon-level training–testing split, with 44 lemons per class for training and 12 per class for testing. Ten-fold cross-validation was performed by randomly selecting lemons, including all their corresponding samples, within the train–test split. All observations from each lemon were kept in the same partition. Normalization and mRMR feature selection were fitted using only the training data and applied to the test data. Ten-fold cross-validation was performed on the data for final evaluation. As training and inference times were not recorded, computational complexity is reported analytically rather than through measured execution times.

Experiments were conducted on a Dell Precision 7820 Tower workstation with two Intel Xeon Silver 4214R processors (2.40 GHz), approximately 64 GB RAM, and an NVIDIA Quadro RTX 5000 GPU (16 GB), running 64-bit Windows 10 Pro for Workstations and MATLAB R2023b Update 6.

\vspace{-4.5mm}
\subsection{State-of-the-Art Comparison}
\begin{figure}
    \centering
    \includegraphics[width=1\linewidth]{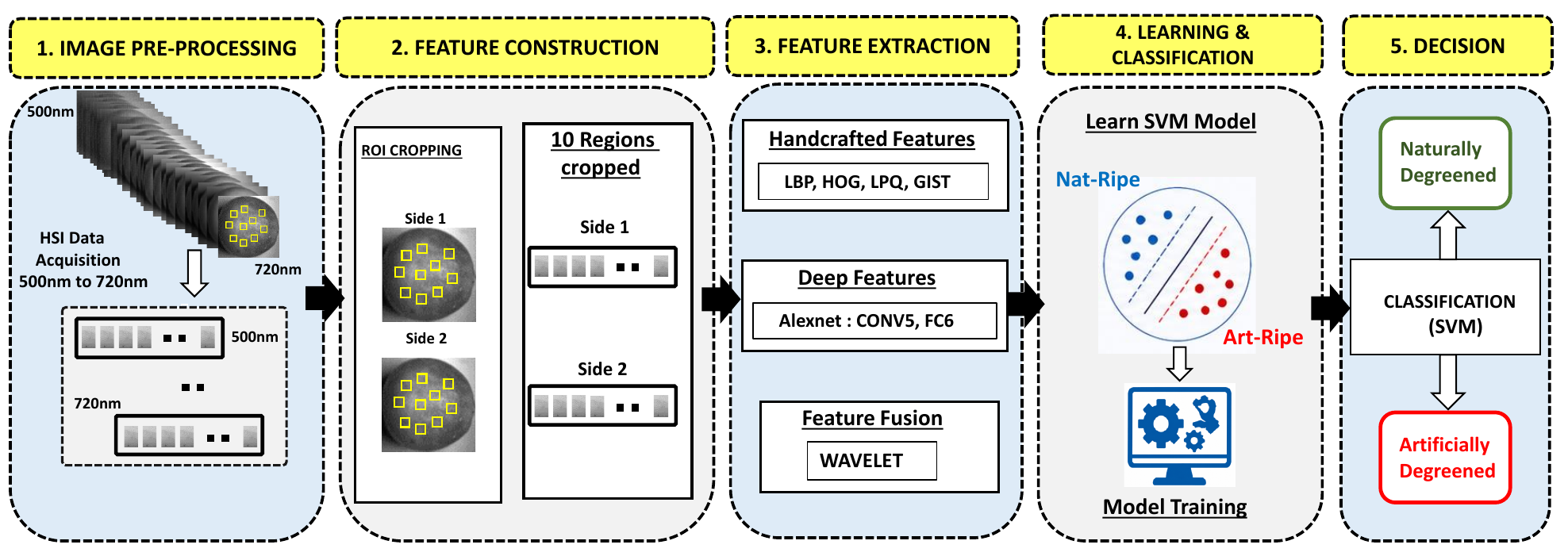}
    \caption{Overall workflow of the hyperspectral imaging framework for artificial degreening detection, including handcrafted feature extraction, deep feature extraction, spectral image fusion, and SVM-based classification.}
    \label{fig:methodology}
    \vspace{-3mm}
\end{figure}

\vspace{-2mm}
\label{ssec:sota}
To evaluate the proposed framework, handcrafted feature descriptors and deep learning-based feature representations are used as comparative baselines, as illustrated in Fig.~\ref{fig:methodology}. The handcrafted descriptors, namely Local Binary Patterns (LBP), Histogram of Oriented Gradients (HOG), Local Phase Quantization (LPQ), and GIST, are employed to characterize texture and structural information from individual hyperspectral bands \cite{prabhu}. In addition, deep feature representations are extracted from the CONV5 and FC6 layers of the pretrained AlexNet model to capture higher-level image characteristics \cite{vetrekar2022collaborative}. For each spectral band, the extracted feature vectors are independently classified using a linear Support Vector Machine (SVM), allowing the performance of different feature representations to be compared across the spectral range.
\vspace{-4mm}

To investigate the contribution of combined spectral information, Discrete Wavelet Transform (DWT)-based image fusion \cite{vetrekar2022collaborative} is applied across all 23 spectral bands to generate a fused image representation. The fused representation is subsequently evaluated using the same handcrafted and deep feature extraction methods, followed by SVM classification. This comparison examines the performance of individual-band representations relative to the evaluated DWT-based fused representation.

\vspace{-4mm}
\section{Experiments and Results}
\vspace{-2mm}
\label{sec:results}
This section evaluates the proposed hyperspectral imaging framework for distinguishing naturally and artificially degreened lemons. The comparative evaluation includes handcrafted descriptors (LBP, HOG, LPQ, and GIST) \cite{prabhu} and deep features extracted from the CONV5 and FC6 layers of AlexNet, classified using SVM separately on each of the 23 spectral bands and on the corresponding wavelet-fused representations \cite{vetrekar2022collaborative}. In contrast, the proposed framework combines BSIF and Log-Gabor (LG) descriptors across all 23 bands into a single feature representation, followed by mRMR feature selection and DNN classification. Classification accuracy and F1-score are used to compare the methods.
\vspace{-10mm}
\begin{table}[ht]
\centering

\caption{Distribution of HLD lemons and image observations across the training and testing sets}
\footnotesize
\setlength{\tabcolsep}{5pt}
\renewcommand{\arraystretch}{1.1}
\resizebox{\linewidth}{!}{%
\begin{tabular}{|l|l|c|c|c|}
\hline
\textbf{Data Partition} & \textbf{Category} & \textbf{Number of Lemons} & \textbf{Image Observations} & \textbf{Total Observations} \\
\hline
\multirow{2}{*}{Training Set}
& Natural Degreened & 44 & 80960 & \multirow{2}{*}{161920} \\ \cline{2-4}
& Artificial Degreened & 44 & 80960 & \\
\hline
\multirow{2}{*}{Testing Set}
& Natural Degreened & 12 & 22080 & \multirow{2}{*}{44160} \\ \cline{2-4}
& Artificial Degreened & 12 & 22080 & \\
\hline
\textbf{Total} & \textbf{Both Classes} & \textbf{112} & \textbf{206080} & \textbf{206080} \\
\hline
\end{tabular}%
}
\label{tab:specil_partition}
\vspace{-6mm}
\end{table}

The Hyperspectral Lemon Degreening (HLD) database contains 112 lemons, comprising 56 \textit{naturally degreened }and 56 \textit{artificially degreened} lemons. Evaluation is performed using an 80:20 train--test split at the lemon level, with 44 lemons per class randomly assigned to training and 12 per class to testing, yielding 88 training and 24 testing lemons. Ten-fold cross-validation is performed by randomly selecting lemons and including all their corresponding observations within the training data for model selection. All observations from a given lemon, including those acquired across different regions, sides, and imaging sessions, remain exclusively within the same partition to prevent data leakage.
\vspace{-4mm}
\subsection{Evaluation-1: Handcrafted Feature Descriptors}
\begin{figure}
    \centering
    \includegraphics[width=1\linewidth]{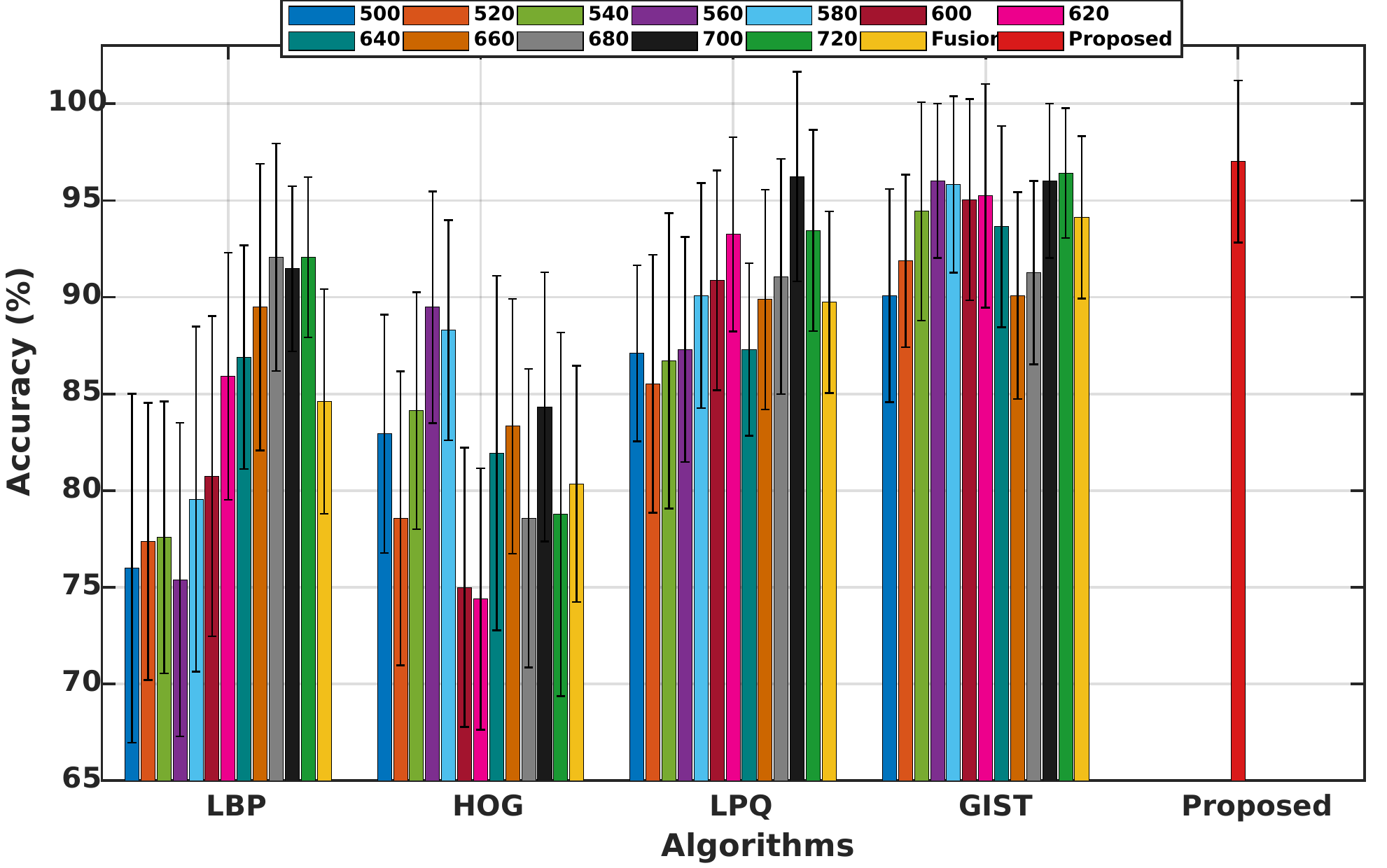}
    \caption{Classification accuracy (\%) achieved by different handcrafted feature descriptors across the six best-performing spectral bands and the fused spectral representation in comparison to the proposed approach.}
    \label{fig:handcrafted}
    \vspace{-6mm}
\end{figure}

\vspace{-2mm}
In this experiment, four handcrafted feature descriptors, namely LBP, HOG, LPQ, and GIST, were evaluated using an SVM classifier to assess their discriminative performance across individual hyperspectral bands for artificial degreening detection. Table~\ref{tab:handcrafted} summarizes the classification accuracy and F1-score across all 23 spectral bands and the wavelet-fused representations, while Fig.~\ref{fig:handcrafted} presents the corresponding performance comparison. The results are compared with the proposed framework, which combines BSIF and Log-Gabor (LG) features, mRMR feature selection, and a DNN classifier.

\begin{table*}[!t]
\centering
\caption{Performance comparison of the proposed approach with handcrafted feature descriptors across individual spectral bands and wavelet fusion. Meth. = method, Met. = metric, \textit{acc} = classification accuracy (\%), \textit{f1} = F1-score (\%), and Fus = fusion.}
\label{tab:handcrafted}
\scriptsize
\setlength{\tabcolsep}{3pt}

\resizebox{\textwidth}{!}{%
\begin{tabular}{|c|c|*{23}{c|}c|}
\hline
\multirow{2}{*}{\textbf{Meth.}} &
\multirow{2}{*}{\textbf{Met.}} &
\multicolumn{23}{c|}{\textbf{Spectral Bands (nm)}} &
\multirow{2}{*}{\textbf{Fus}}\\
\cline{3-25}
&&
500&510&520&530&540&550&560&570&580&590&
600&610&620&630&640&650&660&670&680&690&
700&710&720&\\
\hline\hline

\multirow{2}{*}{LBP}
& \textit{acc}
&76.0&76.6&77.4&80.8&77.6&81.2&75.4&81.9&79.6&84.1&80.8&89.5&85.9&86.5&86.9&89.7&89.5&89.3&92.1&90.5&91.5&91.5&\textcolor{blue}{92.1}
&\multirow{2}{*}{84.6}\\
\cline{2-25}
& \textit{f1}
&76.5&77.2&76.8&80.9&77.4&80.5&74.3&82.2&78.5&83.3&80.3&89.6&85.4&86.2&87.0&89.1&89.0&89.0&91.8&90.1&91.2&91.0&\textcolor{blue}{91.8}
&\\
\hline\hline

\multirow{2}{*}{HOG}
& \textit{acc}
&82.9&78.0&78.6&83.3&84.1&84.3&\textcolor{blue}{89.5}&84.9&88.3&68.3&75.0&70.6&74.4&77.0&81.9&76.6&83.3&80.4&78.6&81.2&84.3&83.7&78.8
&\multirow{2}{*}{80.4}\\
\cline{2-25}
& \textit{f1}
&82.9&78.1&78.5&83.7&84.1&84.2&\textcolor{blue}{89.5}&84.6&87.9&66.3&72.8&70.6&75.1&78.2&83.1&77.5&82.9&79.4&77.4&81.0&84.7&83.6&78.3
&\\
\hline\hline

\multirow{2}{*}{LPQ}
& \textit{acc}
&87.1&87.1&85.5&78.4&86.7&81.0&87.3&86.5&90.1&91.7&90.9&90.7&93.3&94.3&87.3&93.5&89.9&93.1&91.1&94.1&\textcolor{blue}{96.2}&95.2&93.5
&\multirow{2}{*}{89.7}\\
\cline{2-25}
& \textit{f1}
&86.9&86.6&85.6&78.7&86.7&81.5&87.0&86.4&89.7&91.6&90.9&91.0&93.1&94.2&87.2&93.3&89.5&92.9&91.2&94.0&\textcolor{blue}{96.0}&95.2&93.1
&\\
\hline\hline

\multirow{2}{*}{GIST}
& \textit{acc}
&90.1&91.7&91.9&94.3&94.4&94.4&97.0&95.4&95.8&95.4&95.0&94.4&95.2&94.6&93.7&95.2&90.1&88.7&91.3&94.8&97.0&97.0&\textcolor{blue}{97.4}
&\multirow{2}{*}{94.1}\\
\cline{2-25}
& \textit{f1}
&90.2&91.7&92.0&94.1&94.4&94.5&96.8&95.3&95.7&95.3&95.1&94.4&95.1&94.7&93.6&95.3&90.3&88.6&91.3&94.9&97.0&97.0&\textcolor{blue}{97.4}
&\\
\hline\hline

\multirow{2}{*}{\textbf{Our}}
& \textit{acc}
& \multicolumn{24}{c|}{\textcolor{blue}{97.02 }}\\
\cline{2-26}
& \textit{f1}
& \multicolumn{24}{c|}{\textcolor{blue}{97.00}}\\
\hline
\end{tabular}%
}
\vspace{-4mm}
\end{table*}

The major findings are summarized as follows:

\begin{itemize}[label=\textbullet]
    \item As shown in Fig.~\ref{fig:handcrafted}, the proposed method achieved an average classification accuracy of 97.02\% and an F1-score of 97.00\%. These results demonstrate the effectiveness of the proposed feature-fusion and classification framework under the evaluated experimental conditions.

    \item Among the individual-band handcrafted baselines, GIST-SVM achieved the highest accuracy and F1-score, both 97.4\%, at 720 nm. LPQ-SVM achieved 96.2\% accuracy and 96.0\% F1-score at 700 nm, while the highest accuracies obtained by LBP-SVM and HOG-SVM were 92.1\% and 89.5\%, respectively. The GIST-SVM result at 720 nm was slightly higher than the average accuracy of the proposed method, highlighting the discriminative potential of this individual spectral band.

    \item For the wavelet-fused representations, GIST-SVM achieved an accuracy of 94.1\%, followed by LPQ-SVM at 89.7\%, LBP-SVM at 84.6\%, and HOG-SVM at 80.4\%. For all four descriptors, the best-performing individual spectral band yielded a higher accuracy than the corresponding wavelet-fused representation. This suggests that the evaluated fusion procedure did not consistently improve classification performance over the most discriminative individual band.

    \item Several bands toward the higher end of the spectral range produced strong results, particularly for GIST and LPQ. However, the performance trend was not uniform across all descriptors and wavelengths. These findings suggest that classification performance depends on both the selected spectral band and the feature descriptor used to represent the lemon surface.
\end{itemize}

\subsection{Evaluation-2: Deep Feature Descriptors}
\begin{figure}[!htbp]
    \centering
    \includegraphics[width=0.85\linewidth]{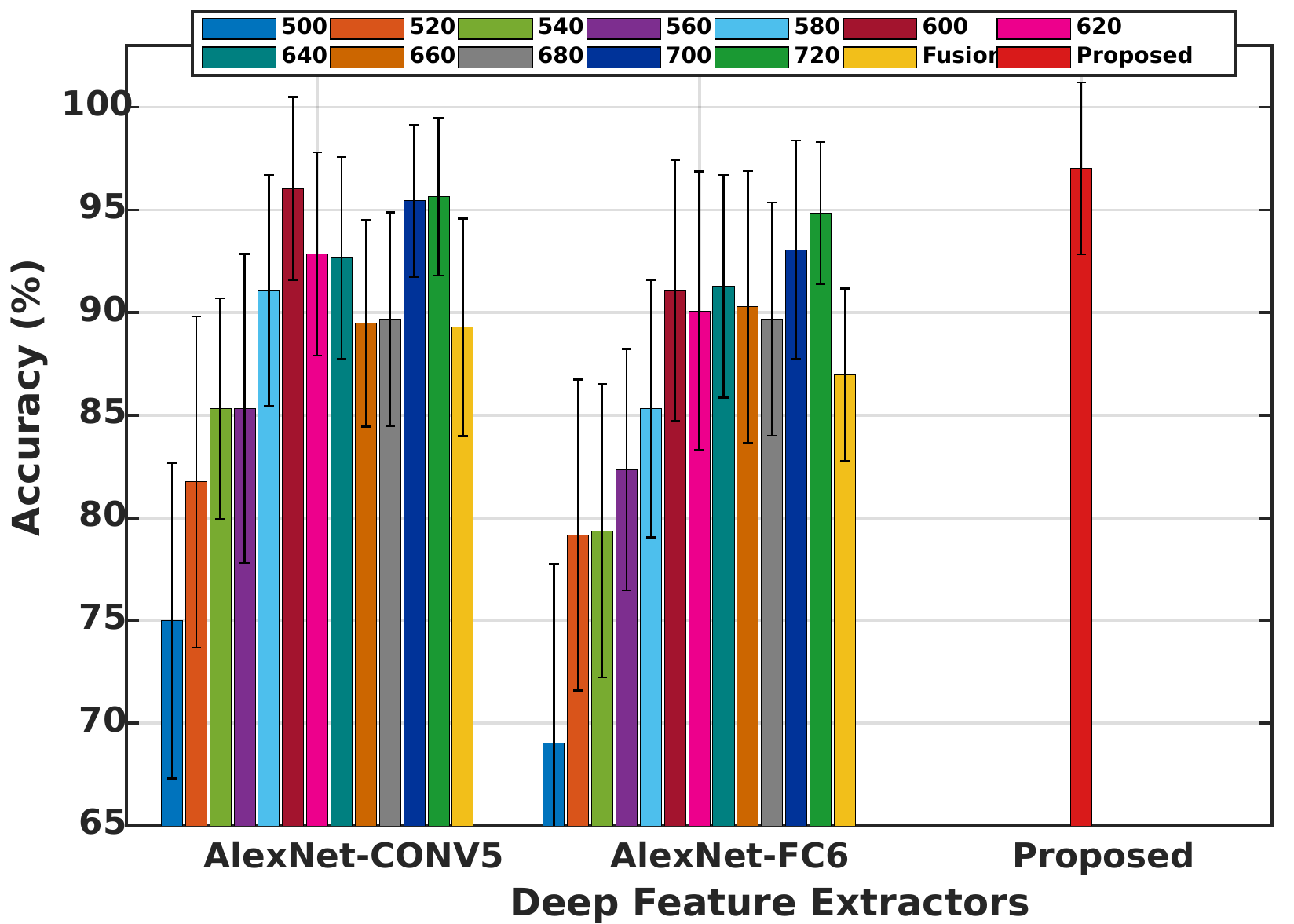}
    \caption{Classification accuracy (\%) of AlexNet deep feature descriptors (CONV5 and FC6) across the six best-performing spectral bands and the fused spectral representation in comparison to proposed approach.}
    \label{fig:deepfeatures}
\end{figure}

\vspace{-2mm}
In this experiment, deep feature representations extracted from the CONV5 and FC6 layers of pretrained AlexNet were evaluated using an SVM classifier to assess their discriminative performance across individual hyperspectral bands for artificial degreening detection. Table~\ref{tab:deep_results} summarizes the classification accuracy and F1-score obtained using both feature representations, while Fig.~\ref{fig:deepfeatures} presents the corresponding performance comparison. The results are compared with those obtained using the proposed framework, which integrates BSIF and Log-Gabor (LG) features, mRMR feature selection, and a DNN classifier.

\begin{table*}[!t]
\centering
\caption{Performance comparison of the proposed approach with deep feature extraction methods across individual spectral bands and wavelet fusion. Meth. = method, Met. = metric, \textit{acc} = classification accuracy (\%), \textit{f1} = F1-score (\%), and Fus = fusion.}
\label{tab:deep_results}
\scriptsize
\setlength{\tabcolsep}{3pt}

\resizebox{\textwidth}{!}{%
\begin{tabular}{|c|c|*{23}{c|}c|}
\hline
\multirow{2}{*}{\textbf{Meth.}} &
\multirow{2}{*}{\textbf{Met.}} &
\multicolumn{23}{c|}{\textbf{Spectral Bands (nm)}} &
\multirow{2}{*}{\textbf{Fus}}\\
\cline{3-25}
&&
500&510&520&530&540&550&560&570&580&590&
600&610&620&630&640&650&660&670&680&690&
700&710&720&\\
\hline\hline

\multirow{2}{*}{CONV5}
& \textit{acc}
&75.0&80.2&81.8&83.1&85.3&87.9&85.3&87.5&91.1&93.3&96.0&92.3&92.9&91.5&92.7&89.3&89.5&88.7&89.7&93.3&95.4&\textcolor{blue}{96.2}&95.6
&\multirow{2}{*}{89.3}\\
\cline{2-25}
& \textit{f1}
&75.5&79.6&81.5&83.4&85.3&87.7&85.5&87.4&91.1&93.1&95.8&92.1&92.8&91.6&92.7&89.3&89.3&88.4&89.5&93.4&95.5&\textcolor{blue}{96.3}&95.7
&\\
\hline\hline

\multirow{2}{*}{FC6}
& \textit{acc}
&69.1&76.8&79.2&82.9&79.4&79.2&82.3&86.9&85.3&91.9&91.1&92.9&90.1&89.7&91.3&91.9&90.3&87.9&89.7&90.1&93.1&94.8&\textcolor{blue}{94.8}
&\multirow{2}{*}{87.0}\\
\cline{2-25}
& \textit{f1}
&68.6&77.0&79.0&82.8&80.1&79.4&82.3&87.0&85.4&91.9&91.2&92.8&90.3&89.8&91.5&92.1&90.1&87.7&89.5&90.0&93.4&94.8&\textcolor{blue}{95.0}
&\\
\hline\hline

\multirow{2}{*}{\textbf{Our}}
& \textit{acc}
& \multicolumn{24}{c|}{\textcolor{blue}{97.02 }}\\
\cline{2-26}
& \textit{f1}
& \multicolumn{24}{c|}{\textcolor{blue}{97.00}}\\
\hline

\end{tabular}%
}
\vspace{-4mm}
\end{table*}

The major findings are summarized as follows:
\begin{itemize}[label=\textbullet]
    \item The proposed method achieved an average classification accuracy of 97.02\% and an F1-score of 97.00\%. These results indicate strong classification performance compared with the evaluated AlexNet-based feature representations.

    \item Among the deep feature descriptors, CONV5-SVM achieved the highest accuracy of 96.2\% at 710 nm, with an F1-score of 96.3\%. It also achieved an accuracy of 96.0\% at 600 nm. In comparison, FC6-SVM achieved a maximum accuracy of 94.8\% at both 710 nm and 720 nm, with an F1-score of 95.0\% at 720 nm. These results indicate that classification performance varies with the AlexNet feature layer and the selected spectral band.

    \item Wavelet-based fusion yielded classification accuracies of 89.3\% for CONV5-SVM and 87.0\% for FC6-SVM. These results were lower than the corresponding best individual-band accuracies, suggesting that the evaluated fusion procedure did not improve performance over the most discriminative individual bands for these deep feature representations.

    \item Both AlexNet-based descriptors achieved relatively strong results in several bands toward the higher end of the evaluated spectral range. However, performance varied across wavelengths, indicating that the contribution of spectral information depends on the feature representation and the specific band being evaluated.
\end{itemize}

\vspace{-4mm}
Overall, the results demonstrate the potential of hyperspectral imaging for lemon degreening detection. GIST-SVM achieved the highest individual-band accuracy of 97.4\% at 720 nm, while AlexNet-CONV5 achieved 96.2\% at 710 nm. The proposed BSIF–LG framework with mRMR feature selection and DNN classification achieved an highest average accuracy of 97.02\% and an F1-score of 97.00\%. Although GIST-SVM achieved a slightly higher accuracy at a single spectral band, the proposed approach achieved competitive performance by integrating information across all 23 spectral bands through feature fusion, rather than relying on an individual band.

\vspace{-2mm}
\subsection{Ablation Study}
\begin{figure}[!t]
\centering

\begin{subfigure}[t]{0.49\columnwidth}
    \centering
    \includegraphics[width=\linewidth,height=4.2cm,keepaspectratio=false]{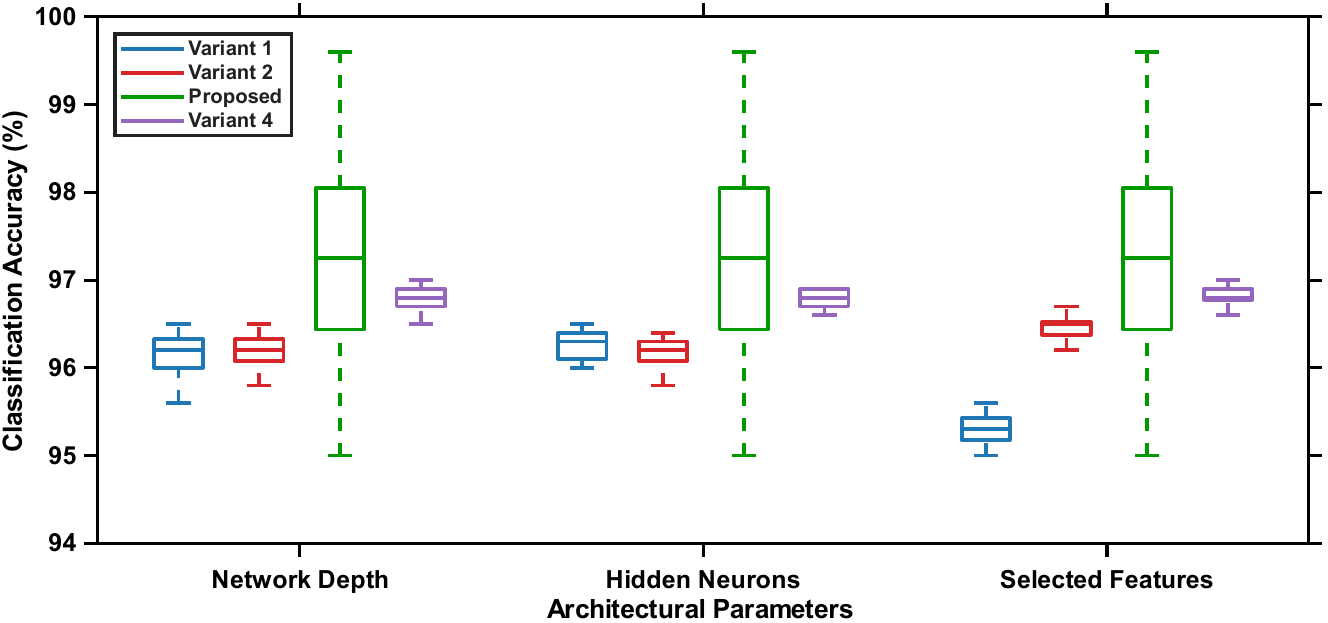}
    \caption{Parameter ablation analysis.}
    \label{fig:ablation1}
\end{subfigure}
\hfill
\begin{subfigure}[t]{0.49\columnwidth}
    \centering
    \includegraphics[width=\linewidth,height=4.2cm,keepaspectratio=false]{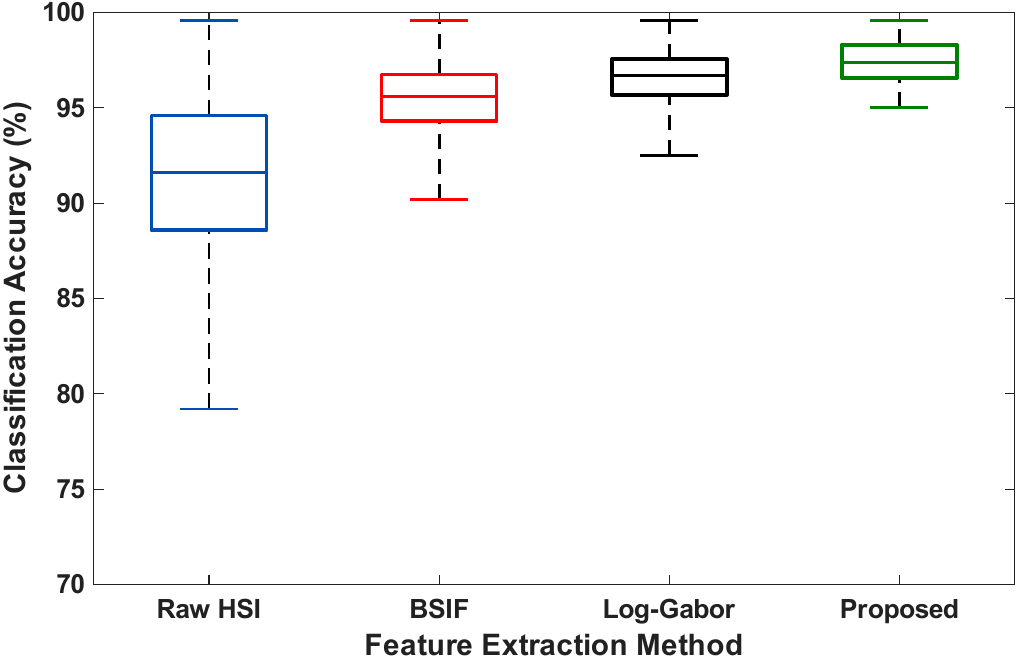}
    \caption{Feature extraction comparison.}
    \label{fig:ablation2}
\end{subfigure}

\vspace{-2mm}
\caption{Ablation study of the proposed framework. (a) Accuracy for different network depths, hidden neuron configurations, and selected feature dimensions. Green boxplots indicate the optimal configuration used for the Proposed Method (b) Accuracy obtained using different feature extraction methods.}
\label{fig:ablation}
\vspace{-4mm}
\end{figure}

\vspace{-2mm}
An ablation study was performed to evaluate the contribution of the proposed DNN architecture and the adopted feature extraction strategy. The results are summarized in Tables~\ref{tab:ablation} and \ref{tab:feature_ablation}, and Figures~\ref{fig:ablation1} and \ref{fig:ablation2}.

\begin{table}[!t]
\centering
\caption{Ablation study on the effect of network depth, hidden neuron configuration, and selected deep features.}
\label{tab:ablation}
\renewcommand{\arraystretch}{1.15}
\resizebox{\columnwidth}{!}{
\begin{tabular}{|l|c|c|c|c|}
\hline
\textbf{Study} & \textbf{Hidden Layers} & \textbf{Neuron Configuration} & \textbf{Selected Features} & \textbf{Accuracy (\%)} \\
\hline

\multirow{4}{*}{Effect of Network Depth}
& 1 & (256) & 300 & 96.23 \\
& 2 & (256,128) & 300 & 96.23 \\
& \textbf{3 (Proposed)} & \textbf{(256,128,64)} & \textbf{300} & \textbf{97.02} \\
& 4 & (256,128,64,32) & 300 & 96.88 \\
\hline

\multirow{4}{*}{Effect of Hidden Neurons}
& 3 & (64,32,16) & 300 & 96.23 \\
& 3 & (128,64,32) & 300 & 96.02 \\
& \textbf{3 (Proposed)} & \textbf{(256,128,64)} & \textbf{300} & \textbf{97.02} \\
& 3 & (512,256,128) & 300 & 96.83 \\
\hline

\multirow{4}{*}{Effect of Selected Features}
& 3 & (256,128,64) & 100 & 95.24 \\
& 3 & (256,128,64) & 200 & 96.43 \\
& \textbf{3 (Proposed)} & \textbf{(256,128,64)} & \textbf{300} & \textbf{97.02} \\
& 3 & (256,128,64) & 400 & 97.02 \\
\hline
\end{tabular}
}
\end{table}
For the proposed method, network depth, hidden neuron configuration, and selected feature dimension were investigated. Increasing the depth from one to three hidden layers improved the classification accuracy from 96.23\% to 97.02\%, while a fourth layer slightly reduced the performance (96.88\%). Similarly, the $(256,128,64)$ neuron configuration achieved the highest accuracy (97.02\%), while both smaller and larger networks produced slightly lower results. Feature selection experiments further showed that selecting 300 features provided the best trade-off between performance and complexity, with no additional improvement when 400 features were used.

\vspace{-1mm}
\begin{table}[!t]
\centering
\caption{Ablation study on the effect of feature extraction methods.}
\label{tab:feature_ablation}
\renewcommand{\arraystretch}{1.15}
\resizebox{0.7\columnwidth}{!}{
\begin{tabular}{|l|c|}
\hline
\textbf{Feature Extraction Method} & \textbf{Accuracy (\%)} \\
\hline
Raw HSI Features & 91.32\% \\
BSIF Features & 95.45\% \\
Log-Gabor Features & {96.61\%} \\
\textbf {BSIF + Log-Gabor (Proposed Method)} & \textbf{97.02\%} \\
\hline
\end{tabular}
}
\vspace{-6mm}
\end{table}

A second ablation study evaluated the effect of feature extraction. Using raw hyperspectral features directly as DNN input achieved 91.32\% accuracy. Incorporating only BSIF features improved the accuracy to 95.45\%, while Log-Gabor features further increased it to 96.61\%. The proposed BSIF--LG feature fusion obtained the highest accuracy of 97.02\%, demonstrating that the complementary texture information extracted by both descriptors significantly enhances classification performance.
\vspace{-4mm}

\subsection{Threats to Validity}
\vspace{-2mm}

Several limitations should be considered when interpreting the results. First, the HLD database comprises 112 lemons of a single variety obtained from the Horticulture Department, which may limit generalizability to other cultivars, growing regions, maturity stages, and postharvest conditions. Artificial degreening was performed under a single condition under expert supervision. Evaluation using samples from different sources, seasons, and degreening conditions is needed to assess the robustness of the proposed framework. Second, the evaluation uses an 80:20 train--test split at the lemon level, with 10-fold cross-validation performed on the dataset at lemon level. Although this protocol prevents observations from the same lemon from appearing in both training and test sets, evaluation on independent datasets is needed to establish generalizability. Further assessment under varied imaging conditions, equipment, and postharvest handling environments is required to determine practical applicability. Finally, the proposed framework integrates established feature descriptors, feature selection, and DNN-based classification. Although the results demonstrate its potential to distinguish naturally and artificially degreened lemons under the evaluated conditions, further validation is required to establish its generalizability and suitability for practical postharvest inspection.

\vspace{-2mm}
\section{Conclusion}
\vspace{-4mm}
\label{sec:conclusion}
This study presents a hyperspectral imaging framework for non-destructive differentiation between naturally and artificially degreened lemons. The framework integrates BSIF and Log-Gabor (LG) features extracted across 23 spectral bands, followed by mRMR feature selection and DNN classification. It is evaluated using a customized imaging system and the Hyperspectral Lemon Degreening (HLD) database, comprising 206,080 image observations from 112 lemons. The proposed method achieved an highest average accuracy of 97.02\% and an F1-score of 97.00\% using an 80:20 lemon-level train--test split, with 10-fold cross-validation performed on the dataset at lemon level. GIST-SVM achieved 97.4\% accuracy at 720 nm, while AlexNet-CONV5 achieved 96.2\% at 710 nm. These results demonstrate the performance of the proposed multi-band feature-fusion framework relative to the evaluated baselines. The HLD database provides a resource for further research in hyperspectral lemon assessment. Future work will investigate the framework across different lemon varieties, seasons, degreening conditions, and imaging environments to assess its generalizability and potential for real-time postharvest inspection.
\vspace{-2mm}

 \section{Acknowledgement}
 \vspace{-4mm}
 This work is supported by Department of Science \& Technology(DST), India (Grant No.SP/YO/2021/2023(G)

% \end{credits}
% %
% % ---- Bibliography ----
% %
% % BibTeX users should specify bibliography style 'splncs04'.
% % References will then be sorted and formatted in the correct style.
% %
% % \bibliographystyle{splncs04}
% % \bibliography{mybibliography}
\scriptsize
\bibliographystyle{splncs04}
\bibliography{references}  
\end{document}